\documentclass{article}

\PassOptionsToPackage{numbers, compress}{natbib}
\usepackage[main, final]{neurips_2026}

\usepackage[utf8]{inputenc}
\usepackage[T1]{fontenc}
\usepackage{hyperref}
\usepackage{url}
\usepackage{booktabs}
\usepackage{amsfonts}
\usepackage{nicefrac}
\usepackage{microtype}
\usepackage{xcolor}
\usepackage{xspace}
\usepackage{graphicx}
\usepackage{amsmath}
\usepackage{amssymb}
\usepackage{multirow}
\usepackage{tikz}
\usepackage{enumitem}
\usepackage{algorithm}
\usepackage{caption}
\usepackage{adjustbox}
\usepackage{tabularx}
\usepackage{makecell}
\usepackage[capitalize,noabbrev]{cleveref}

\usetikzlibrary{positioning,arrows.meta,shapes,fit,backgrounds,calc}

\newcommand{\nbf}[1]{{\noindent \textbf{#1}}}
\hypersetup{
    colorlinks=true,
    linkcolor=[rgb]{0.1,0.1,0.5},
    citecolor=[rgb]{0.1,0.1,0.5},
    urlcolor=[rgb]{0.1,0.1,0.5}
}

\def\paperTitle{Modality-Depth Routing for \\ Visual Reasoning in VLM Post-Training}
\title{\paperTitle}

\author{
  Yiming Ren$^{1,2}$\thanks{Equal contribution.} \quad
  Yiran Xu$^{1}$\footnotemark[1] \quad
  Chufan Shi$^{1}$ \quad
  Yu Qiao$^{2}$ \quad
  Junjie Wang$^{1}$\thanks{Corresponding authors.} \quad
  Yujiu Yang$^{1}$\footnotemark[2] \\
  $^{1}$Tsinghua University \quad
  $^{2}$Shanghai Artificial Intelligence Laboratory
}

\newcommand{\method}{\textsc{MDA}\xspace}

\definecolor{lightgray}{gray}{0.92}
\definecolor{visblue}{HTML}{4C72B0}
\definecolor{txtorange}{HTML}{DD8452}
\definecolor{frozengray}{HTML}{8C8C8C}
\definecolor{sftred}{HTML}{C44E52}
\definecolor{methodgreen}{HTML}{55A868}

\begin{document}

\maketitle

\begin{abstract}
The prevailing route to stronger visual reasoning in vision-language models (VLMs) builds costly Chain-of-Thought corpora or curated step-by-step rationales, concentrating progress in well-resourced industry labs. We ask whether the reasoning signal already present in generic visual instruction data can instead be unlocked through a structural change to the post-training interface itself. At fixed data and capacity, standard supervised fine-tuning (SFT) on a generic instruction mixture partially improves reasoning but homogenizes the modality-depth pathways through which reasoning and perception inputs flow. We isolate two coupled patterns. First, visual and textual representations couple at the deepest layer: cross-modal Centered Kernel Alignment (CKA) rises by roughly $12\%$ over the frozen baseline. Second, perception and reasoning inputs are routed through similar late-depth profiles, leaving no mechanism for per-input depth allocation. We propose \textbf{M}odality-\textbf{D}epth \textbf{A}ttention (\method), a lightweight side pathway that adds modality-specific query projections and a sigmoid-gated learnable depth residual. Under a matched protocol on Qwen3-VL-2B, \method improves the reasoning average over SFT by $+3.9$ and keeps perception almost intact, at $0.05\%$ extra parameters. Multiple mechanistic probes converge on the same routing account. The gains extend to Qwen3-VL-8B and transfer to LLaVA-OneVision-7B, suggesting that modality-depth routing may be a general lever for unlocking reasoning from generic instruction data without compromising perception.
\end{abstract}

\section{Introduction}
\label{sec:intro}

\begin{figure}[t]
\centering
\includegraphics[width=\textwidth]{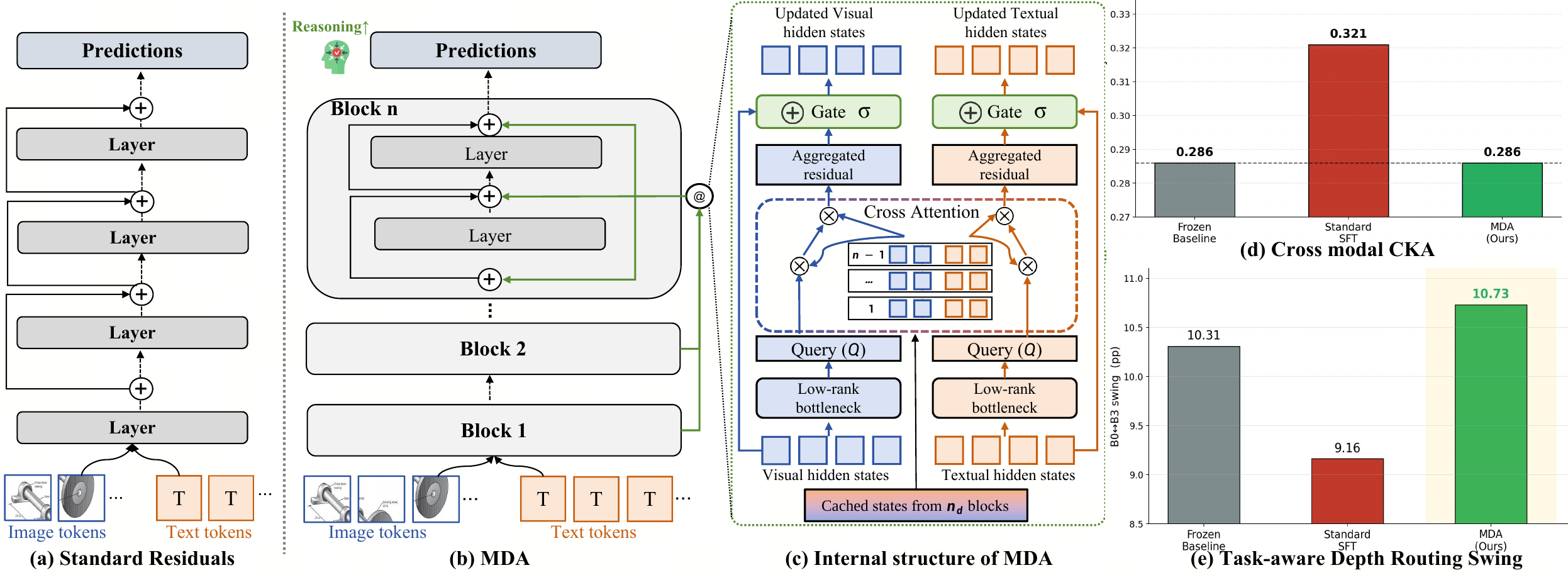}
\caption{Modality-depth homogenization and our routing repair.
\textbf{(a)}~Standard SFT shares a residual stream across modalities.
\textbf{(b)}~\method groups layers into blocks and adds modality-specific, Sigmoid-gated cross-block attention.
\textbf{(c)}~Internal structure of an \method block: modality-specific low-rank queries attend over cached block states and inject a gated depth residual.
\textbf{(d)}~CKA shows \method reverses SFT's modality coupling.
\textbf{(e)}~Routing swing suggests task-aware depth allocation is restored.}
\label{fig:teaser}
\end{figure}
Vision-language models (VLMs)~\cite{liu2024visual,li2024llava,bai2025qwen3,wang2025internvl3} are typically adapted through visual instruction tuning. On generic instruction mixtures that span many domains, this yields only modest reasoning gains on visual reasoning benchmarks~\cite{yue2024mmmu,lu2023mathvista,chen2024we}, while the model routes reasoning and perception inputs through increasingly similar modality-depth profiles, preventing either regime from using task-adapted representations. Two factors are commonly invoked to close this gap. The first is \emph{adding data}: generic image-text mixtures lack step-by-step supervision, motivating reasoning-oriented data pipelines ~\citep{yao2024mulberry,shi2025mathcanvas,zhang2024mavis}. The second is \emph{adding capacity}: the backbone or its adapter may be too small to absorb stronger supervision, motivating larger models or expert-style adapters with higher trainable-parameter budgets~\citep{wu2024mole}.

A third factor receives less attention. At fixed data and capacity, a pre-trained VLM already carries routing flexibility across depth and modality that standard supervised fine-tuning (SFT) does not preserve. The reasoning signal in generic visual instruction data is not absent; it is present but stranded, because the post-training interface fails to deliver it to the pathways that could use it. The bottleneck is structural: it lies in how fine-tuning maps perception and reasoning inputs onto the modality-depth structure of a multimodal transformer~\cite{tenney2019bert,elhage2021mathematical,geva2021transformer}. On reasoning tasks, the visual modality often supplies information that the textual modality cannot recover (e.g., the structure of a chart or fine-grained spatial relations), so the two modalities should remain distinguishable rather than collapse onto each other; high-level inferences are then composed in the deeper blocks of the backbone. On perception tasks, textual routing is more balanced across depth, retaining lexical details from shallow blocks alongside high-level context from deep ones.

Standard post-training does not preserve this distinction. It couples visual and textual representations at the deepest layer (cross-modal Centered Kernel Alignment, CKA, rises sharply above the frozen baseline) and routes inputs from different regimes through similar late-depth profiles. We call this modality-depth homogenization: the modality axis flattens, and the depth axis rigidifies. As a result, the implicit reasoning supervision present in generic instruction data is not fully exploited. On the modality side, once visual and textual streams collapse onto each other in deep layers, the two evidence sources cannot be kept separable enough to support multimodal reasoning, which requires combining heterogeneous signals while keeping them distinguishable. On the depth side, the model cannot meaningfully tell reasoning inputs apart from perception inputs at the routing level, so neither regime receives a depth-allocation pattern tailored to its computational demand, and the reasoning signal carried by the data is absorbed only partially.

Both failures point to the interface, not capacity. We introduce \method~(Sec.~\ref{sec:method}), a small side pathway that runs alongside the backbone and restores both axes. Visual and textual tokens get separate query projections, so the two modalities are aggregated through independent routing queries rather than competing through a single shared one. A learnable Sigmoid gate, initialized near zero, controls how much aggregated cross-block information enters the residual stream, keeping the side pathway dormant early in training and ramping up only after the main optimization stabilizes.

Empirically, on Qwen3-VL-2B~(Sec.~\ref{sec:exp}), \method lifts the reasoning benchmarks average~(over MMMU, MathVista, MMStar) by +3.9 over standard post-training, including +6.9 on MathVista, while also keeping the perception benchmarks~(over POPE, AI2D, TextVQA) average essentially intact (+0.4 over standard SFT, within 0.6 of the frozen baseline), at only 0.05\% extra parameters. Among the configurations we evaluate, this is the strongest joint improvement: standard SFT itself loses 1.0 on perception, and most baselines pay for reasoning gains with perception loss or vice versa; only LoRA-MoE achieves a positive perception delta over SFT, but with a much larger parameter budget and a smaller reasoning gain ($+2.7$ vs.\ $+3.9$). The same design trend extends to Qwen3-VL-8B and transfers to LLaVA-OneVision-7B.

The benchmark results are matched by multiple mechanistic probes (Sec.~\ref{sec:mech}). We probe representational similarity, optimization dynamics, linear recoverability, and depth allocation. Cross-modal centered kernel alignment (CKA) at the deepest layer rises under SFT and returns to the frozen baseline under \method. A modality-specific update rate rises from 46\% under SFT to 98\% under \method. Linear probing of reasoning concepts at the deepest layer recovers 4 points of separability. And a parameter-free depth-contribution probe shows reasoning inputs routing more heavily to deep blocks under \method while perception maintains a balanced shallow-deep allocation. All four signatures shift in the same direction: standard SFT compresses the modality and depth axes, \method restores them.

We highlight our contributions as follows:
\begin{itemize}[itemsep=2pt, parsep=0pt, topsep=0pt, partopsep=0pt, leftmargin=*]
    \item A diagnostic frame. We identify a structural pathology of standard post-training on generic data, \emph{modality-depth homogenization}, and isolate it with four complementary measurements spanning cross-modal representation, optimization, task-relevant separability, and depth allocation.
    \item A regime-adaptive routing module. \method addresses both axes with modality-specific query projections and a Sigmoid-gated depth residual, at $0.05\%$ extra parameters.
    \item Empirical and mechanistic evidence. \method delivers the largest reasoning improvement over standard post-training among the configurations we evaluate, while keeping perception essentially intact; mechanistic probes converge on the routing account, and the effect extends to Qwen3-VL-8B and LLaVA-OneVision-7B.
\end{itemize}

\section{Method: Modality-Depth Attention (MDA)}
\label{sec:method}

\subsection{Shared Residual Adaptation and Modality-Depth Homogenization}
\label{sec:method_setup}

Let $\{H_{\ell}\}_{\ell=1}^{L}$ denote the per-layer hidden states of an $L$-layer multimodal transformer backbone, with residual update $H_{\ell} = H_{\ell-1} + \Delta H_{\ell}$ at layer $\ell$.
We group the backbone into $B$ contiguous depth blocks of size $K$, and denote the corresponding block-level hidden states by $\{H_b\}_{b=1}^{B}$.
Under the residual-stream view of transformers~\citep{tenney2019bert,elhage2021mathematical,geva2021transformer}, the final representation is obtained by accumulating residual updates across successive layers or blocks.
Standard visual instruction tuning adapts this stream through a shared interface, where visual tokens, textual tokens, and different input regimes are optimized through the same backbone pathway.

This shared interface induces two structural limitations for VLM post-training.
The first limitation is \emph{modality homogenization}: visual and textual tokens are adapted through a common residual pathway, even though they carry different forms of evidence and may require different update directions during post-training~\citep{zhang2024redundancy,tong2024eyeswideshut}.
This coupling is useful for late semantic alignment, but it can be restrictive for visual reasoning, where visual evidence and textual operators should remain distinguishable before being composed for prediction.
A routing interface for post-training should therefore allow the two modalities to retrieve depth information through separate routes.

The second limitation is \emph{depth homogenization}: the standard residual interface provides no explicit input-conditioned mechanism for selecting which depth blocks should contribute most strongly to the current prediction. Reasoning-oriented inputs particularly benefit from deeper-block processing, where the model concentrates textual evidence in later blocks for symbolic composition and multi-step inference, whereas perception-oriented inputs are less sensitive to depth allocation. A shared depth profile across input regimes is therefore insufficient: it averages out the deep-block emphasis that reasoning specifically needs, leaving the model unable to allocate extra capacity to inputs whose computational demand differs from the average.

These limitations motivate three design requirements.
(1) the routing should be \emph{modality-specific}, so that visual and textual tokens are not forced to share a single query over depth.
(2) it should be \emph{input-adaptive}, so that different examples can induce different block allocations.
(3) it should be \emph{conservatively gated}, so that the auxiliary pathway starts close to the pretrained residual stream and does not destabilize early post-training.
The next subsection instantiates these requirements as \method, a lightweight side pathway with modality-specific queries and a sigmoid-gated cross-block residual.
These requirements turn the diagnosis of modality--depth homogenization into an architectural constraint: the post-training interface must separate modality routes, adapt depth allocation to the input, and preserve the pretrained residual stream during early optimization.

\subsection{\method: Modality-Specific Gated Cross-Block Routing}
\label{sec:method_module}

\method is a lightweight side pathway inserted at the block boundaries of the backbone.
It implements the routing requirements in Sec.~\ref{sec:method_setup} by combining modality-specific queries, input-conditioned cross-block attention, and gated residual injection.
The main transformer stream is not structurally modified; the side pathway only determines how information from previous depth blocks is reintroduced into the current hidden state.

\nbf{Setup.}
Let $d$ be the hidden size of the backbone, $L$ the number of transformer layers, and $K$ the block size.
We partition the backbone into $B=L/K$ contiguous depth blocks.
At the end of block $b \in \{1,\ldots,B\}$, the backbone produces hidden states $H_b \in \mathbb{R}^{n \times T \times d}$, where $n$ is the batch size and $T$ is the sequence length.
Visual and textual token positions are identified by a binary modality mask $M \in \{0,1\}^{n \times T}$, where $M_{i,t}=1$ indicates that token $t$ of example $i$ is visual.
When applied to hidden states, $M$ is broadcast along the feature dimension.
At block boundary $b$, \method reads the current block output $H_b$ and the available block outputs $\{H_1,\ldots,H_b\}$.

\nbf{Modality-specific query construction.}
For each modality $m \in \{\mathrm{vis},\mathrm{txt}\}$, \method first summarizes the current hidden state into an example-level modality context.
The visual and textual contexts are obtained by masked mean pooling, $c_i^m = \sum_t M_{i,t}^{(m)} H_b[i,t,:] / (\sum_t M_{i,t}^{(m)} + \epsilon)$, where $M^{(\mathrm{vis})}=M$, $M^{(\mathrm{txt})}=1-M$, and $\epsilon$ is a small constant guarding against degenerate masks. Each context is then mapped to a depth-query by an independent bottleneck projection $q_i^m = W_q^m c_i^m$, where $W_q^m = W_{2,q}^m W_{1,q}^m$ with $W_{1,q}^m \in \mathbb{R}^{r_b \times d}$ and $W_{2,q}^m \in \mathbb{R}^{d \times r_b}$.
The projections $W_q^{\mathrm{vis}}$ and $W_q^{\mathrm{txt}}$ are not shared.
This separation allows visual and textual tokens to induce different depth-retrieval patterns instead of competing through a single query over blocks.
We use example-level modality contexts rather than token-level queries, so that routing reflects the input regime while avoiding unstable token-wise depth selection.

\nbf{Cross-block attention over depth.}
Given a modality-specific query $q_i^m$, \method attends over previous block outputs along the block dimension.
The keys are RMS-normalized block states, while the values are the original unnormalized block states.
For token $t$ of example $i$, the score assigned to block $b' \leq b$ is $s_{i,t,b'}^m = \bigl\langle q_i^m, \mathrm{RMSNorm}(H_{b'})[i,t,:] \bigr\rangle$, and the depth weights $\pi_{i,t,b'}^m = \mathrm{softmax}_{b'}(s_{i,t,b'}^m)$ are normalized over the $b$ available block indices. The modality-specific cross-block aggregate is then
\begin{equation}
\label{eq:maattnres_aggregate}
    A^m[i,t,:]
    =
    b \cdot \sum_{b'=1}^{b} \pi_{i,t,b'}^m H_{b'}[i,t,:].
\end{equation}

\nbf{Gated residual injection.}
The cross-block aggregate is not directly written into the backbone stream.
Instead, a per-block and per-modality scalar gate interpolates between the current hidden state and the modality-specific aggregate:
\begin{equation}
\label{eq:maattnres_gate}
    H_b^{m,\mathrm{out}}
    =
    \bigl(1-\sigma(\alpha_b^m)\bigr)H_b
    +
    \sigma(\alpha_b^m)A^m,
    \qquad
    m \in \{\mathrm{vis},\mathrm{txt}\}.
\end{equation}
The visual and textual outputs are then spliced back via the modality mask, $H_{b+1} = M \odot H_b^{\mathrm{vis},\mathrm{out}} + (1-M) \odot H_b^{\mathrm{txt},\mathrm{out}}$, preserving the backbone interface so that the next transformer block receives a standard hidden-state tensor in $\mathbb{R}^{n \times T \times d}$.

\nbf{Trainable components.}
The computation above introduces only two types of trainable components.
The first is the pair of modality-specific query projections $W_q^{\mathrm{vis}}$ and $W_q^{\mathrm{txt}}$.
The second is the set of scalar gates $\{\alpha_b^{\mathrm{vis}},\alpha_b^{\mathrm{txt}}\}_{b=1}^{B}$.
No learned key or value projection is introduced; the block outputs themselves serve as keys and values for cross-block routing.
Thus, the added parameters are concentrated on routing rather than on feature transformation.

\subsection{Design Properties}
\label{sec:method_properties}

\method is designed as a conservative routing interface rather than a new feature-transformation module.
We initialize every gate as $\alpha_b^m=-2$, so that $\sigma(\alpha_b^m)\approx 0.12$ at the start of post-training.
By \cref{eq:maattnres_gate}, the side pathway is weakly active at initialization, while the pretrained residual stream dominates.
This avoids introducing an always-on cross-depth path before the post-training dynamics have stabilized, while still allowing gradients to update the routing pathway from the beginning.

The parameter overhead is small.
For Qwen3-VL-2B~\citep{bai2025qwen3}, we use $d=2048$, $L=28$, $K=7$, $B=4$, and $r_b=128$.
The two modality-specific query projections and the $2B$ scalar gates add about $1.05$M parameters, corresponding to approximately $0.05\%$ of the $2$B backbone.
Because \method introduces no learned key or value projections, the added capacity is concentrated on selecting routes over existing block states rather than constructing a parallel adapter.

\method is closest to attention residuals, which provide cross-block residual access through depth-wise aggregation~\citep{team2026kimi}.
The difference is that \method makes this access modality-specific and post-training-compatible.
Prior attention-residual designs use a shared query over depth and an effectively always-on residual path.
\method instead separates the depth query by modality and gates the residual contribution during adaptation.
These two changes help adapt generic cross-block aggregation into a modality-aware routing interface for VLM post-training.

\section{Experiments}
\label{sec:exp}

\subsection{Experimental Setup}

Our primary controlled study post-trains Qwen3-VL-2B~\citep{bai2025qwen3} on a generic, open-source visual instruction mixture (LLaVA-instruct-mix-VSFT, $259$K samples), without reasoning-specific filtering, additional reasoning data, or curated chain-of-thought rationales.
All methods share the same data, optimizer, batch size, learning-rate schedule, number of epochs, decoding protocol, and answer-extraction rules.
At evaluation time we disable chain-of-thought prompting; each model produces a direct short answer to objective-format questions, so that differences reflect the post-training interface rather than response-length or prompting effects.
We evaluate on two slices: reasoning (MMMU, MathVista, MMStar) and perception (POPE, AI2D, TextVQA).
Benchmark-specific item filters and full protocol details are given in Sec.~\ref{app:eval}.

\nbf{Run-to-run stability.}
Main benchmark numbers are reported as single-run point estimates, which is common in compute-intensive large-scale VLM evaluations~\citep{bai2025qwen3,wang2025internvl3}.

\subsection{Main Results}

\begin{table}[t]
\centering
\small
\caption{Main results on Qwen3-VL-2B (matched evaluation protocol). Reasoning slice $=$ \{MMMU, MathVista, MMStar\}; Perception slice $=$ \{POPE, AI2D, TextVQA\}. \method achieves the largest improvement of reasoning and perception over standard post-training among the methods we evaluate.}
\label{tab:main_results}
\setlength{\tabcolsep}{4pt}
\begin{tabular}{l|c|ccc|c|ccc}
\toprule
\multirow{2}{*}{Method} & R-Avg & \multirow{2}{*}{MMMU} & \multirow{2}{*}{MathVista} & \multirow{2}{*}{MMStar} & P-Avg & \multirow{2}{*}{POPE} & \multirow{2}{*}{AI2D} & \multirow{2}{*}{TextVQA} \\
& {\scriptsize (3-bench)} & & & & {\scriptsize (3-bench)} & & & \\
\midrule
Frozen Baseline & 47.3 & 42.2 & 49.1 & 50.7 & 80.9 & 88.4 & 75.4 & 78.8 \\
Standard SFT & 49.2 & 41.6 & 54.4 & 51.5 & 79.9 & 87.4 & 75.1 & 77.3 \\
Weight Decay & 50.6 & 43.1 & 56.7 & 51.9 & 79.0 & 86.3 & 73.6 & 77.1 \\
rsLoRA~\citep{kalajdzievski2023rslora} & 47.5 & 42.0 & 50.9 & 49.5 & 79.3 & 88.2 & 73.2 & 76.6 \\
PiSSA~\citep{meng2024pissa} & 41.9 & 37.4 & 40.6 & 47.6 & 77.0 & 88.8 & 66.4 & 75.7 \\
LoRA-MoE~\citep{wu2024mole} & 51.9 & 43.9 & 58.3 & 53.6 & 80.1 & 87.5 & 75.3 & 77.6 \\
Attention Residual~\citep{team2026kimi} & 47.6 & 44.0 & 50.7 & 48.2 & 76.3 & 84.7 & 69.1 & 75.2 \\
\midrule
\method (Ours) & 53.1 & 44.6 & 61.3 & 53.3 & 80.3 & 88.3 & 75.2 & 77.3 \\
\bottomrule
\end{tabular}
\end{table}

Table~\ref{tab:main_results} reports the head-to-head comparison on six benchmarks chosen to probe both reasoning and perception. The headline observation is that \method substantially improves reasoning while keeping perception essentially intact; among the configurations we evaluate, no other method achieves a comparable reasoning gain without giving up perception. Standard SFT improves Reasoning from $47.3$ to $49.2$ but reduces Perception from $80.9$ to $79.9$, consistent with the reasoning--perception trade-off reported in prior work on low-rank post-training. Stronger regularization (Weight Decay) and the variants rsLoRA and PiSSA shift this trade-off but do not remove it. LoRA-MoE, the capacity-adding baseline with a larger trainable-parameter budget, reaches a higher Reasoning average ($51.9$) but still falls $1.2$ points short of \method, and its Perception ($80.1$) only marginally exceeds Standard SFT and remains below the Frozen Baseline; simply scaling adapter capacity does not fully close the gap. The most informative baseline is the un-gated Attention Residual: although it provides cross-depth access, it performs worse than Standard SFT on Reasoning ($47.6$) and substantially worse on Perception ($76.3$). This pattern is consistent with the view that cross-depth aggregation alone is not sufficient, and that the side pathway must be conservative at initialization and modality-specific during routing. \method satisfies both conditions and achieves the largest joint improvement we observe: $+3.9$ Reasoning and $+0.4$ Perception over Standard SFT under a matched trainable-parameter budget. The only other configuration with a positive perception delta over SFT is LoRA-MoE ($+2.7$, $+0.2$), but with a substantially larger trainable-parameter budget and a smaller reasoning gain. We defer the mechanistic interpretation to Sec.~\ref{sec:mech}.

\subsection{Ablation Study}
We ablate \method on the same six-benchmark slice (Table~\ref{tab:ablations}), stripping one design component at a time. Removing the modality split costs $2.2$ Reasoning points, and degrading the input-adaptive query to a fixed query costs $2.7$. The last two rows ablate the \emph{inner bottleneck} of the modality-specific query projection (the dimension $r_b$ in $W_q^m$). Both extremes hurt: $r_b{=}4$ under-parameterizes the routing query and $r_b{=}256$ over-parameterizes it, leaving $r_b{=}128$ as the working point we use throughout.

\begin{table}[t]
\centering
\small
\caption{\method ablations on Qwen3-VL-2B on the same six benchmarks as Table~\ref{tab:main_results}. Removing the modality split or the input-adaptive query each costs a non-trivial Reasoning point. The final two rows probe the inner bottleneck of the modality-specific query projection.}
\label{tab:ablations}
\setlength{\tabcolsep}{4pt}
\begin{tabular}{l|c|ccc|c}
\toprule
Variant & \textbf{R-Avg} & MMMU & MathVista & MMStar & \textbf{P-Avg} \\
\midrule
\textbf{\method (Default)} & 53.1 & 44.6 & 61.3 & 53.3 & 80.3 \\
$\;\;$Shared query (no modality split) & 50.9 & 46.5 & 54.6 & 51.5 & 79.9 \\
$\;\;$Fixed query (input-independent) & 50.4 & 45.2 & 54.8 & 51.3 & 80.2 \\
$\;\;$Token-level routing (no block structure) & 50.4 & 44.7 & 54.6 & 51.9 & 80.0 \\
$\;\;$Inner bottleneck $r_b{=}4$ (under-capacity) & 50.4 & 45.6 & 54.6 & 50.9 & 78.3 \\
$\;\;$Inner bottleneck $r_b{=}256$ (over-capacity) & 51.7 & 43.9 & 58.2 & 52.9 & 79.9 \\
\bottomrule
\end{tabular}
\end{table}

\section{Mechanistic Analysis}
\label{sec:mech}

We complement the empirical results with four mechanistic probes, organized around the two pathologies of Sec.~\ref{sec:method}. The probes are deliberately diverse so that they examine the hypothesized mechanism from independent angles. Three are quantitative population-level measurements: cross-modal CKA at the deepest layer (Sec.~\ref{sec:cka}), a modality-specific update rate during training (Sec.~\ref{sec:gc}), and linear concept probing (Sec.~\ref{sec:lp}). The fourth is a qualitative per-input visualization of how the trained models route concrete examples through different depths (Sec.~\ref{sec:depth_viz}). The probes are not designed to isolate a single causal pathway; rather, they test whether independent signatures predicted by the modality-depth homogenization hypothesis move coherently across model variants. Across representation similarity, optimization direction, linear recoverability, and residual-depth allocation, we observe a coherent pattern across all four probes, suggesting that standard SFT reduces modality-depth differentiation while \method restores it. Taken together, the probes provide converging evidence that the gains of \method are consistent with reduced modality coupling and more adaptive depth allocation, rather than with incidental capacity differences.

\subsection{Reversing Deep Modality Collapse}

\subsubsection{Cross-Modal CKA at the Deepest Layer}
\label{sec:cka}

We compute Centered Kernel Alignment between visual-token and textual-token hidden states at every transformer layer of Qwen3-VL-2B. A high CKA at a given layer signals representational coupling, a low value signals separation. Figure~\ref{fig:teaser}(d) summarizes the result at the deepest layer (layer~$27$): the frozen baseline sits at $\mathrm{CKA}{=}0.286$, standard post-training raises this to $0.321$ ($+0.035$ absolute, $12\%$ relative), consistent with the modality homogenization identified in Sec.~\ref{sec:method}, and \method returns the deepest-layer CKA to $0.286$, matching the frozen-baseline level of modality separation. This direction is consistent with the hypothesis that the side pathway mitigates the modality coupling that would otherwise affect the main residual stream.

\subsubsection{Modality-Specific Update Rate}
\label{sec:gc}

CKA captures modality separation at the level of resulting representations. A complementary, optimization-level view asks whether the post-training updates themselves keep the two modalities on distinct directions. At each training step we run a single forward and backward pass and read two gradients: $g_{\mathrm{txt}}$ at the text-embedding output and $g_{\mathrm{vis}}$ at the visual-encoder output (both from the same forward pass; only the entry point differs). We compute the cosine similarity $\mathrm{cos}(g_{\mathrm{vis}}, g_{\mathrm{txt}})$ and report the fraction of sampled steps on which this cosine is negative. We call this fraction the \emph{modality-specific update rate}: a high rate indicates that the optimizer is moving the visual-side and the textual-side gradients in opposing directions on most steps, while a rate near $50\%$ indicates that the two gradients are not aligned in either direction. Full implementation details are given in Appendix~\ref{app:probe}.

Standard SFT yields a modality-specific update rate of $46\%$, indicating that the visual and textual gradient signals are not reliably aligned in either direction across training. Under \method the rate rises to $98\%$ (Table~\ref{tab:gc}), indicating that the two modalities receive opposing gradient directions on nearly every training step. This is consistent with the representational separation observed by CKA, and is consistent with the side pathway providing the optimizer a structural mechanism for keeping modality-specific contributions more distinct during adaptation.

\subsection{Adaptive Depth Allocation}
\label{sec:depth_viz}

The depth homogenization problem predicts that standard post-training should force every input to draw its final-layer evidence from the same depth profile, while \method should restore a regime-conditional depth-allocation pattern. We test this prediction with a parameter-free per-sample probe and a single population-level summary statistic.

\nbf{Probe construction.} Following the residual-stream analysis in mechanistic interpretability~\citep{elhage2021mathematical}, any transformer's final hidden state can be written as
\begin{equation*}
    X_{\text{final}} = X_{\text{embed}} + \Delta X_{B_0} + \Delta X_{B_1} + \Delta X_{B_2} + \Delta X_{B_3},
\end{equation*}
where $\Delta X_{B_i}$ is the cumulative residual update produced by block $i$. We probe each block's \emph{actual information-update contribution} via the normalized L2 norm of its residual output,
\begin{equation*}
    \mathrm{Contribution}(B_i) = \frac{\lVert\Delta X_{B_i}\rVert_2}{\sum_j \lVert\Delta X_{B_j}\rVert_2}.
\end{equation*}
This probe reads no model parameter; it measures the actual energy each block deposits into the residual stream, a quantity defined for any transformer regardless of whether it carries an explicit depth-gating parameter. The Frozen Baseline, Standard SFT, and \method can therefore be placed on exactly the same footing.

\nbf{Routing swing.} For each input $x$, we summarize its textual-channel depth allocation by the \emph{routing swing}, defined as $\mathrm{swing}(x)=\mathrm{Contribution}(B_3 \mid x)-\mathrm{Contribution}(B_0 \mid x)$, which measures the net shift of textual routing from the shallowest block to the deepest block.A large positive swing indicates that the input concentrates its textual evidence in deep blocks (semantic processing at depth); a moderate swing indicates a more balanced shallow-deep allocation. At the population level, we measure the \emph{task-aware swing}
\begin{equation*}
    \Delta_{\text{task}} = \overline{\mathrm{swing}}_{R} - \overline{\mathrm{swing}}_{P},
\end{equation*}
the gap between the mean reasoning swing and the mean perception swing: a large gap means the model allocates different depth profiles to the two regimes, while a small gap means inputs share a task-agnostic profile. We compute both quantities on $1500$ samples ($250$ per benchmark $\times$ $6$ main-table benchmarks).

\begin{figure}[h]
\centering
\includegraphics[width=\textwidth]{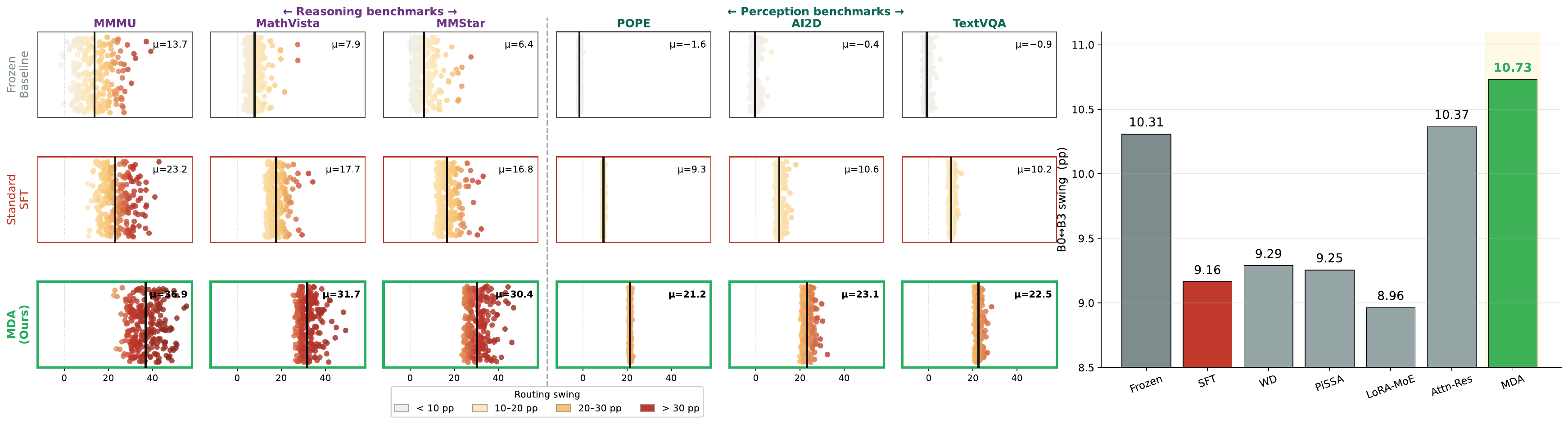}
\caption{Adaptive depth allocation across reasoning and perception benchmarks.
\textbf{(Left)} Per-sample routing swing ($B_3{-}B_0$, pp). Each dot is one sample; black line = mean; green border = \method. \method shows large swings on reasoning inputs and moderate swings on perception; SFT is uniformly pale across both task types.
\textbf{(Right)} Population-level task-aware swing $\Delta_{\text{task}}$. \method achieves the largest value, a post-training configuration that clearly exceeds the Frozen Baseline.}
\label{fig:depth_top10}
\end{figure}

\nbf{Per-sample view (Figure~\ref{fig:depth_top10}, left).} Under Standard SFT the dot clouds are relatively more similar across the six benchmarks: all means fall in a narrow $9$--$23$\,pp band, and the shape of the reasoning clouds is relatively less distinguishable from the perception clouds. This is the signature of a regime-agnostic late-depth profile. Under \method, the picture reorganizes along the task axis: the three reasoning benchmarks produce concentrated warm clouds around $30$--$37$\,pp, deeper than the perception clouds around $21$--$23$\,pp. The Frozen Baseline sits between the two extremes with a weaker but visible reasoning-vs-perception separation. The per-sample view therefore reveals two effects simultaneously: \method pushes reasoning inputs toward deep-block routing (a semantics-at-depth regime), and it keeps perception inputs on a more balanced shallow-deep allocation, consistent with perception needing to retain early-block lexical cues alongside high-level context from deep blocks.

\nbf{Aggregate task-aware swing (Figure~\ref{fig:depth_top10}, right).} The population-level $\Delta_{\text{task}}$ sharpens the ranking. \method attains the largest task-aware swing ($10.73$\,pp), above the un-gated Attention Residual ($10.37$\,pp) and the Frozen Baseline ($10.31$\,pp). In contrast, Standard SFT ($9.16$\,pp), Weight Decay ($9.29$\,pp), PiSSA ($9.25$\,pp), and LoRA-MoE ($8.96$\,pp) all fall below the Frozen Baseline, suggesting that standard post-training may compress the backbone's natural task-aware depth routing rather than improving it. \method most clearly restores and amplifies task-aware routing beyond the pre-trained level among the post-training configurations we evaluate.

\nbf{Interpretation.} Taken together, the two panels place reasoning and perception on opposite sides of an input-conditional depth-allocation axis that \method appears to maintain. Reasoning inputs concentrate in deep blocks, consistent with a regime in which the model integrates high-level semantic evidence from both modalities. Perception inputs, in contrast, retain a more balanced shallow-deep allocation in the textual channel: low-level lexical cues need to be preserved in early blocks and then fused with deep context at the output. Standard post-training tends to collapse both regimes onto a single compressed profile; \method restores the distinction, achieving the largest task-aware swing among the variants we tested.

\subsection{Linear Concept Probing}
\label{sec:lp}

Our fourth probe asks a different question. Regardless of how representations are organized internally, can a downstream classifier still recover reasoning concepts from them? For this probe, we use a held-out reasoning-oriented benchmark from our evaluation suite, freeze each post-trained model, extract hidden states at the final pre-output position of layer $27$, and train a linear classifier on the selected benchmark's samples to predict the correct multiple-choice answer (Table~\ref{tab:lp}).

\begin{table}[t]

\begin{minipage}[t]{0.48\textwidth}
\centering
\small
\captionof{table}{Modality-specific update rate. Fraction of training steps on which at the visual-encoder output and at the text-embedding output point in opposing directions.}
\label{tab:gc}
\begin{tabular*}{\linewidth}{@{\extracolsep{\fill}}lc@{}}
\toprule
Condition & Update Rate \\
\midrule
Standard SFT & $46\%$ \\
\textbf{\method (Ours)} & $\mathbf{98\%}$ \\
\bottomrule
\end{tabular*}
\end{minipage}
\hfill
\begin{minipage}[t]{0.48\textwidth}
\centering
\small
\captionof{table}{Linear probing accuracy at layer~$27$ on a held-out reasoning benchmark. A linear classifier trained on the deepest hidden states to predict the correct multiple-choice answer.}
\label{tab:lp}
\begin{tabular*}{\linewidth}{@{\extracolsep{\fill}}lc@{}}
\toprule
Condition & LP Acc. \\
\midrule
Standard SFT & $52.3\%$ \\
\textbf{\method (Ours)} & $\mathbf{56.3\%}$ \\
\bottomrule
\end{tabular*}
\end{minipage}
\end{table}

Standard post-training leaves reasoning concepts only weakly linearly recoverable from the deepest hidden states ($52.3\%$). \method recovers $4.0$ percentage points of this separability, lifting the linear-probe accuracy to $56.3\%$. The direction of the change is consistent with the $+3.9$-point Reasoning gain in Table~\ref{tab:main_results} and corroborates the view that the gains of \method are accompanied by more linearly separable reasoning-relevant structure in deep representations.

\subsection{Extensibility}
\label{sec:ext}

Table~\ref{tab:extensibility} reports reasoning numbers of \method under two stress tests: scaling the same architecture to Qwen3-VL-8B, and transferring to a different visual-encoder family (LLaVA-OneVision-7B). The improvement over Standard SFT is preserved in both settings, indicating that \method is not specific to one backbone or one encoder family. R-Avg improves by $+1.1$ on Qwen3-VL-8B and $+1.5$ on LLaVA-OneVision-7B, with single-benchmark gains of $+2.6$ on MathVista at the 8B scale and $+3.5$ on MMMU on LOV-7B. The 8B improvement is smaller than the $+3.9$ observed at 2B, consistent with stronger backbones leaving less reasoning headroom for post-training to recover. The two backbones also differ in their fusion design (Qwen3-VL uses native multimodal pretraining, while LLaVA-OneVision adopts a connector-based interface), so consistent gains across both suggest that the routing repair is not tied to a specific fusion architecture.

\begin{table}
\centering
\small
\caption{Extensibility of \method across scales and architectures. Reasoning benchmarks (MMMU, MathVista, MMStar) are drawn from the main-paper slice. \method improves reasoning over Standard SFT at both the 8B scale and on a different architecture family.}

\label{tab:extensibility}
\setlength{\tabcolsep}{6pt}
\begin{tabular}{ll|ccc|c}
\toprule
Model & Method & MMMU & MathVista & MMStar & \textbf{R-Avg} \\
\midrule
\multirow{2}{*}{Qwen3-VL-8B}
& Standard SFT & 58.0 & 73.0 & 63.6 & 64.9 \\
& \textbf{\method (Ours)} & \textbf{58.0} & \textbf{75.6} & \textbf{64.4} & \textbf{66.0} \\
\midrule
\multirow{2}{*}{LLaVA-OneVision-7B}
& Standard SFT & 46.7 & 65.4 & 52.3 & 54.8 \\
& \textbf{\method (Ours)} & \textbf{50.2} & 65.2 & \textbf{53.5} & \textbf{56.3} \\
\bottomrule
\end{tabular}
\end{table}

\section{Related Work}
\label{sec:related}

\nbf{Cross-block residuals.} Mechanistic-interpretability work~\citep{elhage2021mathematical,nostalgebraist2020logitlens,olsson2022context} treats the transformer as an unweighted sum of per-block residual updates; this view underlies our per-block contribution probe in Sec.~\ref{sec:depth_viz}. Recent depth-aggregation residuals~\citep{team2026kimi} add cross-block access but use an always-on auxiliary stream and a single shared query. Our ablations (Sec.~\ref{sec:exp}) show that removing either component costs several reasoning points. \method turns generic cross-block aggregation into a regime-adaptive interface that addresses the depth and modality axes simultaneously.

\nbf{Modality collapse.} A separate line of work documents how visual tokens dilute the language stream~\citep{zhang2024redundancy} and how multimodal training induces representation alignment that is sometimes detrimental~\citep{tong2024eyeswideshut}. We connect this thread to a deep-layer footprint via cross-modal CKA (Sec.~\ref{sec:cka}) and to an optimization-level analogue via modality gradient divergence (Sec.~\ref{sec:gc}). Architectural methods such as Q-Former~\citep{li2023blip2} redesign fusion before the backbone; \method instead decouples modalities \emph{inside} the backbone via a side pathway, composable with front-end fusion modules.

\nbf{Post-training trade-offs.} Prior work reports that visual instruction tuning trades perception against reasoning~\citep{tong2024eyeswideshut}, that low-rank post-training can suppress pre-trained capabilities~\citep{biderman2024lora}, and that adapter variants~\citep{meng2024pissa,kalajdzievski2023rslora} or MoE adapters~\citep{wu2024mole} mitigate the cost via alternative parameterizations. These works characterize the cost as inherent to low-rank adaptation rather than localizing its structural origin in the post-training interface itself. We give a structural diagnosis, measure it with four probes, and show that a small architectural intervention removes the trade-off rather than rebalancing it.

\section{Conclusion}
\label{sec:conclusion}

Complex visual reasoning is shaped not only by supervision quality or adaptation capacity, but also by how post-training routes different inputs through the pre-trained backbone. We characterize a structural pattern of standard post-training, \emph{modality-depth homogenization}, in which visual and textual representations couple at the deepest layer and inputs from different regimes are routed through similar depth profiles. \method, a parameter-efficient side pathway with modality-specific queries and a conservative Sigmoid-gated residual, improves reasoning by $+3.9$ over Standard SFT on Qwen3-VL-2B while keeping perception essentially intact, and four mechanistic probes provide converging evidence that the gains are consistent with the routing interpretation. The same design trend extends to Qwen3-VL-8B and transfers to LLaVA-OneVision-7B.

\begin{ack}
This work was partly supported by the National Natural Science Foundation of China (Grant No.~62576191) and the Shenzhen Science and Technology Program (ZDCY20250901103533010).
\end{ack}
\newpage
\bibliographystyle{unsrtnat}
\bibliography{references}

\newpage
\appendix
\section{Limitations and Scope}
\label{sec:limitations}

The current study evaluates \method on two transformer families (Qwen3-VL and LLaVA-OneVision) at the 2B and 7--8B scales, trained on a single generic instruction mixture. While the consistent gains across these settings suggest the approach generalizes, scaling to larger backbones and more diverse training distributions remains an open question. The mechanistic probes are designed to characterize observable signatures of modality-depth routing rather than to intervene on them; extending the analysis with controlled ablations at the representation level would further strengthen the structural account. The current parameter budget ($0.05\%$ extra parameters) reflects a deliberate design choice for low-overhead post-training; higher-capacity routing variants may offer additional headroom that we have not yet explored. Finally, \method is evaluated in an English-dominant regime; how task-conditional routing behaves under multilingual or code-heavy instruction mixtures is left for future investigation. \method operates inside the backbone and does not alter the vision--language fusion front end, so it is in principle composable with front-end fusion modules such as Q-Former~\citep{li2023blip2}; we have not empirically evaluated this combination.

\section{Implementation and Evaluation Details}
\label{app:details}

This appendix documents the training configuration, evaluation protocol, and mechanistic probes used throughout the main paper. All information is shared across methods unless stated otherwise; no baseline receives special treatment.

\subsection{Training Hyperparameters}
\label{app:train}

Table~\ref{tab:app_training} reports the full training configuration shared by every method in the main paper. The base models (Qwen3-VL-2B and Qwen3-VL-8B~\citep{bai2025qwen3}, and LLaVA-OneVision-7B~\citep{li2024llava}) are publicly released. All LoRA-style baselines and \method use the same optimizer, schedule, batch size, and number of epochs. Method-specific choices are limited to (i) the trainable-parameter budget of each PEFT variant and (ii) the inner bottleneck $r_b$ of \method, which is internal to our side pathway and unrelated to any LoRA rank.

\begin{table}
\centering
\scriptsize
\caption{\textbf{Training hyperparameters} shared across methods for all three backbones. Gradient checkpointing is enabled only for the 8B and LLaVA-OneVision runs. The LLaVA-OneVision column reports the configuration of our LOV-7B transfer run (bottleneck $r_b{=}64$ and a $200\times$ routing-LR multiplier reflecting a different scale of the side-pathway loss on the LLaVA-OneVision backbone).}
\label{tab:app_training}
\setlength{\tabcolsep}{3pt}
\renewcommand{\arraystretch}{1.08}
\begin{tabularx}{\linewidth}{
    >{\raggedright\arraybackslash}p{0.30\linewidth}
    >{\centering\arraybackslash}X
    >{\centering\arraybackslash}X
    >{\centering\arraybackslash}X
}
\toprule
Hyperparameter & Qwen3-VL-2B & Qwen3-VL-8B & LLaVA-OneVision-7B \\
\midrule
Training data & \makecell{LLaVA-instruct\\-mix-VSFT} & \makecell{LLaVA-instruct\\-mix-VSFT} & \makecell{LLaVA-instruct\\-mix-VSFT} \\
Number of samples & $259$K & $259$K & $259$K \\
Epochs & $1$ & $1$ & $1$ \\
Optimizer & AdamW & AdamW & AdamW \\
Learning rate & $5 \times 10^{-6}$ & $5 \times 10^{-6}$ & $2 \times 10^{-5}$ \\
$(\beta_1, \beta_2)$ & $(0.9, 0.999)$ & $(0.9, 0.999)$ & $(0.9, 0.999)$ \\
Weight decay & \makecell{$0.0$\\ except WD: $0.1$} & $0.0$ & $0.0$ \\
LR schedule & \makecell{cosine,\\ linear warm-up} & \makecell{cosine,\\ linear warm-up} & \makecell{cosine,\\ linear warm-up} \\
Warm-up ratio & $0.03$ & $0.03$ & $0.03$ \\
Per-device batch size & $16$ & $2$ & $2$ \\
Gradient accumulation & $1$ & $8$ & $8$ \\
Effective batch size & $16$ & $16$ & $16$ \\
Max sequence length & $2048$ & $2048$ & $2048$ \\
Precision & bf16 & bf16 & bf16 \\
Gradient checkpointing & disabled & enabled & enabled \\
LoRA rank $r$ & $64$ & $32$ & $64$ \\
LoRA $\alpha$ & $2r$ & $2r$ & $2r$ \\
LoRA dropout & $0.05$ & $0.05$ & $0.05$ \\
LoRA target modules & \makecell{$q,k,v,o$\\ + MLP} & \makecell{$q,k,v,o$\\ + MLP} & \makecell{$q,k,v,o$\\ + MLP} \\
\method bottleneck $r_b$ & $128$ & $128$ & $64$ \\
\method block size $K$ & $7$ & $9$ & $7$ \\
\method gate init $\alpha^m_b$ & $-2$ & $-2$ & $0$ \\
\method routing-LR mult. & $50\times$ & $50\times$ & $200\times$ \\
Hardware & \makecell{$1 \times$ NVIDIA H200\\ 140 GB} & \makecell{$1 \times$ NVIDIA H200\\ 140 GB} & \makecell{$1 \times$ NVIDIA H200\\ 140 GB} \\
Approx. wall-clock & $\sim 4.5$ h/run & $\sim 28$ h/run & $\sim 35$ h/run \\
\bottomrule
\end{tabularx}
\end{table}

\nbf{Fixed design decisions.} The generic visual instruction mixture (LLaVA-instruct-mix-VSFT, $259$K samples) is used without any reasoning-oriented filtering or chain-of-thought rationale supplementation. No method uses a custom learning-rate schedule, and no method uses warm-restart. Seeds are fixed to the same value across methods. \method uses LoRA (rank $r{=}64$, $\alpha{=}128$, dropout $0.05$) applied to both the attention projection matrices ($q, k, v, o$) and the MLP projections (gate, up, down) as its primary adaptation interface, with the modality-depth routing side pathway added on top. The trainable-parameter budget is otherwise matched between LoRA-style PEFT baselines and \method's own LoRA component; \method adds only the modality-specific projections and the gate, approximately $1.05$M additional parameters (about $0.05\%$ of the $2$B backbone). The pre-trained transformer weights are left unchanged in all experiments.

\subsection{Evaluation Protocol}
\label{app:eval}

Table~\ref{tab:app_eval_hyperparams} summarizes the decoding and answer-extraction choices used for every benchmark reported in the main paper. A single protocol is applied across all methods.

\begin{table}[h]
\centering
\small
\caption{\textbf{Evaluation hyperparameters} shared across methods and benchmarks. The same decoding configuration is applied to the Frozen Baseline, Standard SFT, all PEFT baselines, and \method.}
\label{tab:app_eval_hyperparams}
\setlength{\tabcolsep}{5pt}
\begin{tabular}{l|c}
\toprule
Setting & Value \\
\midrule
Decoding & greedy (temperature $=0$) \\
Top-$k$ / Top-$p$ & disabled \\
Beam search & disabled \\
Chain-of-thought suppression & \texttt{/no\_think} system message on \texttt{<think>}-capable backbones \\
Max generated tokens (default) & $128$ \\
Max generated tokens (POPE, yes/no) & $32$ \\
Multi-image handling (MMMU) & single-image questions only \\
Open-ended filtering (MMMU, MathVista) & open-ended items skipped \\
Option-extraction fallback & mark incorrect (no retry, no rerank) \\
POPE parsing & output substring-matches ``yes'' $\Rightarrow$ yes, else no \\
TextVQA scoring & VQA-style soft score $\min(\text{count}/3, 1)$ (not official normalization) \\
\bottomrule
\end{tabular}
\end{table}

\nbf{Benchmark-specific filters.} For MMMU we evaluate only the single-image subset and skip items whose answers are open-ended, because multi-image handling and open-ended scoring depend on instruction-following behavior that varies across methods independently of visual reasoning quality. For MathVista we apply the same open-ended filter. For the remaining benchmarks (POPE, AI2D, MMStar, TextVQA) we evaluate on the full public release of each benchmark, using the task-specific prompts and extraction/scoring rules documented in the paragraphs below and in Fig.~\ref{fig:app_prompts}; our rules deviate from the official leaderboards for POPE (substring match) and TextVQA (soft score without punctuation/article normalization), so the corresponding numbers in Table~\ref{tab:main_results} are not directly comparable to the official versions.

\nbf{Rationale for the open-ended filter.} The filter is a deliberate match between the training distribution and the evaluation format, not a benchmark-difficulty shortcut. All post-trained methods in this paper (Standard SFT, all PEFT baselines, and \method) are trained on the same generic visual instruction mixture (LLaVA-instruct-mix-VSFT, $259$K samples), which contains short-form, single-answer supervision and no explicit chain-of-thought rationales. A model post-trained on this mixture is therefore not equipped to produce long free-form reasoning traces or multi-paragraph open-ended explanations, and scoring such generations against reference answers would probe response-format learning rather than visual reasoning. Because our central claim is about modality-depth routing --- not about open-ended generation --- we restrict MMMU and MathVista to items whose answer format matches the short-form supervision seen at training time. The same filter is applied identically to every method (including the Frozen Baseline, which skips post-training entirely and shares only the evaluation protocol), so it does not advantage \method relative to any baseline.

\nbf{Answer formatting.} For all multiple-choice benchmarks the model is asked to produce the answer letter directly (e.g., \texttt{A}). For short-answer benchmarks the model is asked for a short phrase. We never concatenate rationales before the final answer. The option-extraction layer first searches the generated text for an explicit answer phrase (``answer is X'', ``the answer is X'', ``correct answer X''), taking the last such match to accommodate chain-of-thought-style outputs. If no explicit phrase is found, it falls back in order to: a single-letter output, a trailing standalone letter on the last line, a leading letter at the start, the last standalone option letter elsewhere in the text, and finally a bracketed option letter. If none of these patterns match, the item is scored as incorrect.

\nbf{Evaluation prompts.} Figure~\ref{fig:app_prompts} lists the prompt templates used for each benchmark class, exactly as issued by our evaluation code. Templates are shared across methods and backbones. For backbones that expose a \texttt{<think>} control token (Qwen3-VL-2B/8B), a \texttt{/no\_think} \emph{system} message is prepended to each prompt to disable chain-of-thought behavior; backbones without such a token (LLaVA-OneVision-7B) receive the user prompt alone.

\begin{figure}[h]
\centering
\small
\begin{tabular}{|p{0.95\textwidth}|}
\hline
\textbf{Multiple-choice VQA with external options} (MMMU, AI2D, MathVista multiple-choice):\\[2pt]
\texttt{<image>} \\
\texttt{Question: \{question\}} \\
\texttt{Options:} \\
\texttt{A. \{option\_A\}} \\
\texttt{B. \{option\_B\}} \\
\texttt{...} \\
\texttt{Please select the correct answer from the options above. Answer with the option's letter from the given choices directly.} \\
\hline
\textbf{Multiple-choice VQA with inline options} (MMStar; options are already embedded in the question field):\\[2pt]
\texttt{<image>} \\
\texttt{Question: \{question\}} \\
\texttt{Please select the correct answer from the options above. Answer with the option's letter from the given choices directly.} \\
\hline
\textbf{Binary VQA} (POPE):\\[2pt]
\texttt{<image>} \\
\texttt{\{question\}} \\
\texttt{Answer with Yes or No.} \\
\hline
\textbf{Short-answer VQA} (TextVQA):\\[2pt]
\texttt{<image>} \\
\texttt{\{question\}} \\
\texttt{Answer the question using a single word or phrase.} \\
\hline
\end{tabular}
\caption{\textbf{Evaluation prompt templates}, reproduced verbatim from our evaluation code. A single template family is applied to every method and backbone. On backbones that expose a \texttt{<think>} control token, a \texttt{/no\_think} message is prepended as a \emph{system} turn (not shown above); on backbones without such a token, no system turn is added.}
\label{fig:app_prompts}
\end{figure}

\nbf{Scoring.} For the multiple-choice benchmarks (MMMU, MMStar, AI2D, and the MathVista multiple-choice subset) and for POPE, we report accuracy as the number of correct items divided by the number of evaluated items. For TextVQA we report the mean VQA-style soft score, defined per item as $\min(\text{count}(\mathrm{pred})/3,1)$ where $\mathrm{pred}$ is the generated phrase after case-folding and whitespace trimming and $\mathrm{count}(\cdot)$ counts matching reference answers; this follows the VQA-v2 soft-score definition but omits the official punctuation and article normalization, so the reported TextVQA numbers are not directly comparable to the official TextVQA leaderboard. For POPE, the model prediction is normalized by case-insensitive substring match: outputs containing the substring ``yes'' are mapped to \texttt{yes}, all others (including empty strings and refusals) are mapped to \texttt{no}. All reported numbers in the main tables are shown as percentages.

\subsection{Mechanistic Probe Details}
\label{app:probe}

\subsubsection*{Cross-Modal CKA}

We use the linear CKA formulation of \citet{kornblith2019cka}. Given two centered feature matrices $X, Y \in \mathbb{R}^{n \times d}$ on the same $n$ inputs,
\[
\mathrm{CKA}(X, Y) = \frac{\lVert X^\top Y \rVert_F^2}{\lVert X^\top X \rVert_F \cdot \lVert Y^\top Y \rVert_F}.
\]
At each transformer layer $\ell$, for each multimodal input we extract the hidden states at that layer, mean-pool over the visual-token positions to obtain a single visual feature vector, and mean-pool over the textual-token positions to obtain a single textual feature vector. Visual and textual positions are identified from the tokenizer output. To keep the matrices well-conditioned across layers, we keep the leading $64$ feature dimensions per token before pooling. We collect $200$ multimodal inputs from MMMU with a fixed seed, stack the per-sample visual and textual features into matrices $X_\ell$ and $Y_\ell$, and report $\mathrm{CKA}(X_\ell, Y_\ell)$ at the deepest layer (layer $27$ for Qwen3-VL-2B).

\subsubsection*{Modality-Specific Update Rate}

We sample training steps from each post-trained method and, at each sampled step, compute two modality-aligned gradients on the same multimodal training example:
\begin{itemize}[leftmargin=1.4em,itemsep=0pt,topsep=2pt]
    \item $g_{\mathrm{txt}}$: the gradient of the standard causal-LM loss with respect to the output of the text-embedding layer (model.embed\_tokens), captured via a forward hook with \texttt{retain\_grad}.
    \item $g_{\mathrm{vis}}$: the gradient of the same loss with respect to the output of the visual encoder (model.visual or model.vision\_tower), captured via a forward hook with \texttt{retain\_grad}.
\end{itemize}
Both gradients come from a single forward and backward pass; only the entry point at which we read the gradient differs. We flatten the two gradient tensors, truncate them to a common length, and compute their cosine similarity $\mathrm{cos}(g_{\mathrm{vis}}, g_{\mathrm{txt}})$. The \emph{modality-specific update rate} is the fraction of sampled steps on which this cosine is negative, i.e., the gradient signals at the visual and textual entry points point in opposing directions. A high rate indicates that the optimizer's updates separate the two modalities at the input boundary; a rate near $50\%$ indicates that the two gradients are not reliably aligned in either direction.

\subsubsection*{Linear Concept Probing}

We pre-specify a single reasoning-oriented benchmark from our evaluation suite as the held-out target for linear probing. For each method (Frozen Baseline, Standard SFT, and \method), we
\begin{enumerate}[leftmargin=1.4em,itemsep=0pt,topsep=2pt]
    \item freeze the post-trained model;
    \item extract the hidden state at the final pre-output token position of layer $27$ on every evaluated item of the selected benchmark;
    \item train a multinomial logistic-regression classifier (\texttt{LogisticRegression} with \texttt{solver=lbfgs}, \texttt{C=1.0}, \texttt{max\_iter=1000}) to predict the correct multiple-choice letter from this hidden state;
    \item report the mean of $5$-fold cross-validated accuracy on the evaluated subset.
\end{enumerate}
The same layer, hidden-state extraction procedure, and classifier configuration are used across methods, so the difference between Standard SFT and \method reflects changes in the representation rather than changes in the classifier.

\subsubsection*{Per-Block Residual Contribution}

Any transformer's final hidden state can be written as a residual stream
\[
X_{\text{final}} = X_{\text{embed}} + \Delta X_{B_0} + \Delta X_{B_1} + \Delta X_{B_2} + \Delta X_{B_3},
\]
where $\Delta X_{B_i}$ is the cumulative residual update produced by block $i$. The normalized per-block L2 norm contribution is
\[
\mathrm{Contribution}(B_i) \;=\; \frac{\lVert \Delta X_{B_i} \rVert_2}{\sum_j \lVert \Delta X_{B_j} \rVert_2}.
\]
For the visualization in Figure~\ref{fig:depth_top10}, we evaluate this contribution on the final pre-output token position of $1500$ samples ($250$ per benchmark, six main-table benchmarks), separately for the visual and textual channels. The probe reads no model parameter and is well-defined for any transformer (Frozen Baseline, Standard SFT, \method), so the three conditions are compared on the same footing.

\subsection{Perception Extensibility}
\label{app:perc_ext}

To complement the reasoning-only Extensibility results of Table~\ref{tab:extensibility}, we report perception-side scores on the two larger backbones in Table~\ref{tab:perc_ext}. The three perception benchmarks (POPE, AI2D, TextVQA) and their evaluation protocol are the same as in Table~\ref{tab:main_results}. On both Qwen3-VL-8B and LLaVA-OneVision-7B, the MDA P-Avg is within $0.1$ points of the corresponding Standard SFT value, supporting the claim that \method improves reasoning while preserving perception on larger models and across architecture families.

\begin{table}[h]
\centering
\small
\caption{\textbf{Perception-side extensibility.} Perception benchmark scores on Qwen3-VL-8B and LLaVA-OneVision-7B for Standard SFT and \method (same evaluation protocol as Table~\ref{tab:main_results}).}
\label{tab:perc_ext}
\setlength{\tabcolsep}{6pt}
\begin{tabular}{l|l|cccc}
\toprule
Model & Method & POPE & AI2D & TextVQA & \textbf{P-Avg} \\
\midrule
\multirow{2}{*}{Qwen3-VL-8B} & Standard SFT & 89.3 & 82.8 & 82.9 & 85.0 \\
                             & \method      & 88.5 & 83.7 & 83.2 & \textbf{85.1} \\
\midrule
\multirow{2}{*}{LLaVA-OneVision-7B} & Standard SFT & 88.7 & 78.2 & 76.8 & 81.3 \\
                                    & \method      & 88.5 & 79.9 & 75.9 & \textbf{81.4} \\
\bottomrule
\end{tabular}
\end{table}

\subsection{Reproducibility}
\label{app:repro}

We will release training and evaluation code, the trained adapters for the main Qwen3-VL-2B comparison and the Qwen3-VL-8B and LLaVA-OneVision-7B configurations, and the diagnostic scripts used to compute each of the four probes above. All numbers reported in the main paper can be reproduced from the released artifacts under the training and evaluation configurations documented in Appendices~\ref{app:train} and~\ref{app:eval}.

\end{document}